\documentclass{article}

\PassOptionsToPackage{table}{xcolor}
\usepackage{iclr2027_conference}
\usepackage[T1]{fontenc}
\usepackage{times}

\usepackage{amsmath}
\usepackage{amssymb}
\usepackage{array}
\usepackage{booktabs}
\usepackage{graphicx}
\usepackage{float}
\usepackage{microtype}
\usepackage{multirow}
\usepackage{enumitem}
\setlist{nosep,leftmargin=*}
\usepackage{hyperref}
\usepackage{url}

\newcommand{\method}{\textsc{ProxyStaff}}
\newcommand{\Restaurant}{\textsc{Restaurant}}
\newcommand{\MilkTea}{\textsc{MilkTea}}
\newcommand{\rev}{\mathrm{rev}}
\newcommand{\txn}{\mathrm{txn}}

\title{Learning to Staff from Operational Proxies:\\
Towards Win-Win On-Demand Staffing}

\iclrfinalcopy
\author{Jingbo Shang\\
UC San Diego
\And
Xiang Ying\\
Lygo\\
\href{mailto:yingxiang@qtshe.com}{\texttt{yingxiang@qtshe.com}}}

\hypersetup{pdfauthor={Jingbo Shang and Xiang Ying},
  pdftitle={Learning to Staff from Operational Proxies: Towards Win-Win On-Demand Staffing}}


\begin{document}

\maketitle
\lhead{Accepted at ICLR 2027}
\begin{abstract}
On-demand staffing plans labor in advance to meet changing business needs. Ideally, it achieves a win-win outcome for businesses and workers: reducing unnecessary labor-hours while meeting business needs and keeping workloads manageable. However, historical schedules record assigned staffing rather than minimum requirements, so learning from them can reproduce overstaffing. In this paper, we propose \method{}, a general supervision framework that learns staffing requirements from paired business and scheduling records. An operational proxy relates each role's labor to supported revenue and transactions, treating required roles as complementary stages. Its inverse yields minimum staffing requirements under the proxy. These labels enable different backbone models to learn future hourly staffing needs directly from planning-time information, through training from scratch or fine-tuning pretrained models. To evaluate \method{}, we collect two real-world datasets from a restaurant chain with 13 stores and a milk-tea chain with 8 stores. We evaluate six backbones with five random seeds at planning horizons of one and seven days. Across 24 combinations of backbone, chain, and horizon, \method{} meets mean manager-level support with fewer labor-hours in 20 settings. Forecasting business and converting it to staffing achieves this outcome in 13 settings, and learning historical assignments does so in five. With \method{}, four of the six backbones succeed on both chains at both horizons. With N-HiTS, mean labor savings range from 26.7\% to 29.1\%. These results concern proxy-based staffing efficiency; service quality and worker outcomes require prospective validation.
\end{abstract}

\section{Introduction}
On-demand staffing plans labor in advance to meet changing business
needs \citep{ernst2004staff,gurvich2010uncertain}. Restaurant service, for
example, requires chefs, kitchen assistants, and waiters to work together.
The win-win objective is to reduce unnecessary labor while meeting business
needs and keeping workloads manageable. Here, \emph{towards win-win} describes
this design objective: we demonstrate improved staffing under an operational
proxy, with service quality and worker outcomes left for prospective validation.

Historical records lack labels for this goal. Typically, managers create
schedules recording assigned rather than required staffing: scheduling four
workers does not establish whether three could support the same business.
Directly imitating historical
assignments \citep{hussein2017imitation} can therefore reproduce overstaffing,
even when the model predicts those assignments accurately. We ask:
\emph{how can business and scheduling records supervise
staffing that meets business needs with less labor?}

\begin{figure}[t]
  \centering
  \includegraphics[width=\linewidth]{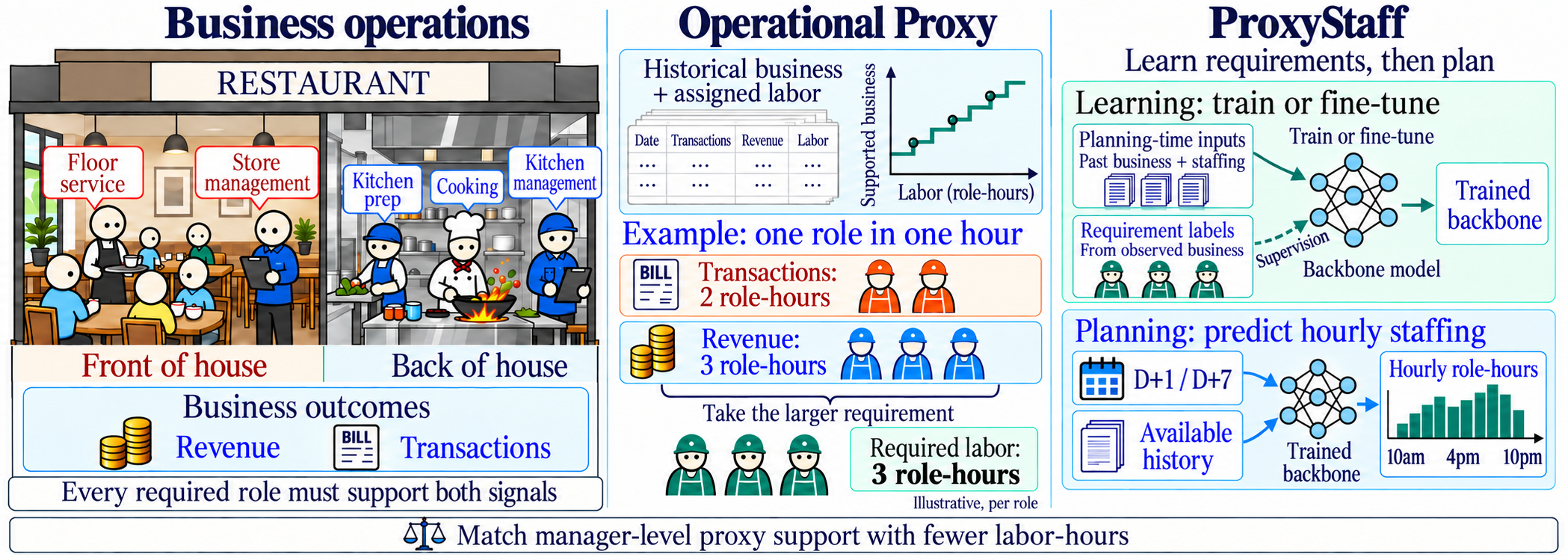}
  \par\vspace{-1mm}
  \caption{Overview of \method{}.
  Left: complementary restaurant roles jointly support business.
  Middle: the proxy converts observed revenue and transactions into labels,
  taking each role's larger requirement to satisfy both signals.
  Right: these labels train or fine-tune a backbone to predict hourly
  requirements 1 or 7 days ahead from planning-time information.
  Numbers are illustrative; requirements are defined under the proxy.}
  \label{fig:overview}
  \vspace{-3mm}
\end{figure}

We observe that paired business records provide evidence of what different
staffing levels have supported. In Figure~\ref{fig:overview} (left),
kitchen assistants prepare ingredients, chefs cook meals, and waiters serve
customers. Each complementary stage must support the business; more chefs
cannot compensate for too few waiters. Records pair each role's labor with
hourly revenue and transactions, suggesting a way to estimate each stage's
support and infer its labor requirements for a given business volume.

We therefore propose \method{}, a general supervision framework that constructs
requirement labels through an \emph{operational proxy}
(Figure~\ref{fig:overview}, middle and right).
The proxy estimates each role's revenue and transaction support from
historical records \citep{aragon2005frontier}. Its inverse finds each role's
minimum labor supporting both signals in each historical hour. These labels
supervise future hourly staffing predictions from planning-time information,
using different backbones trained from scratch or fine-tuned from pretrained models.

A straightforward solution forecasts business, then converts it into staffing
through the proxy. Forecasts are continuous, while staffing levels are discrete:
small errors can cross staffing thresholds, while larger ones may leave
decisions unchanged. Thus, better business forecasts need not improve staffing
\citep{gneiting2011point,donti2017task,elmachtoub2022smart,mandi2024decision}.
Converting observed business into requirements before training instead
aligns the prediction target with staffing. We compare both supervision
frameworks using the same proxy and backbones.

To evaluate \method{}, we collect two real-world datasets of business and
staffing records from 13 restaurant stores and 8 milk-tea stores across two chains.
The restaurant data include 5 roles, while the milk-tea data use a single
aggregate staff role. We evaluate day-ahead and week-ahead planning
(1 and 7 days in advance), reflecting managers' routine lead times for
publishing staffing needs. We test whether predictions match manager support
with less labor under the same proxy.

We compare 6 backbones under three supervision
frameworks: learning historical staffing assignments, forecasting business
followed by proxy inversion, and \method{}. Within each backbone, the frameworks
share planning-time information, fitting budgets, and the calibration
procedure. \method{} improves joint support--labor attainment over both
baselines across multiple backbone models, including N-HiTS
\citep{challu2023nhits} and fine-tuned Chronos-2 \citep{ansari2025chronos2}.
With N-HiTS, \method{} matches or exceeds manager support with less labor
in all 20 runs across two chains, two horizons, and five seeds.
Mean labor savings range from 26.7\% to 29.1\% across the four settings.

Our contributions are:
\begin{itemize}[nosep,leftmargin=*]
 \item \textbf{A general supervision framework for on-demand staffing.}
 \method{} converts historical business and scheduling records into
 proxy-derived requirement labels. Different backbones learn required labor
 directly, without assuming optimal historical schedules.
 \item \textbf{Two real-world staffing datasets and a benchmark.}
 We collect business and staffing records from 13 restaurant and 8 milk-tea
 stores across two chains, with a common proxy-based evaluation of business
 support and labor use.
 \item \textbf{Improved staffing across multiple backbones.}
 Day-ahead and week-ahead experiments with 6 backbones show that \method{}
 helps multiple models, trained from scratch or fine-tuned, match human-manager
 business support under the proxy with fewer labor-hours.
\end{itemize}

\noindent \textbf{Code and data access.} See \mbox{\url{https://github.com/linggongdaka/proxy_staff}}.

\section{Problem Formulation}
\label{sec:problem}

We study advance planning of hourly staffing requirements across stores
within a chain. Let $i=(s,t)$ denote operating hour $t$ at store $s$.
Hourly revenue $y_i^{\rev}$ and transaction count $y_i^{\txn}$ characterize
the observed business's monetary value and volume; a transaction is a bill or order.

Store $s$ requires roles $\mathcal R_s$. A decision assigns $h_{ir}$
role-hours to each $r\in\mathcal R_s$: one worker present for the full hour
contributes one role-hour, so two chefs contribute two cooking role-hours.
We assume that labor adds
within each role and that required roles form complementary stages of a
service workflow. In a restaurant, kitchen assistants prepare ingredients,
chefs turn them into meals, and waiters serve customers
(Figure~\ref{fig:overview}, left). Sufficient staffing is needed at every
stage: more chefs cannot compensate for too few assistants or waiters.
We assess roles separately and require all to support the same business.
This assumes non-substitutability, not statistical independence.
One aggregate staff role gives the single-stage case.

Managers typically arrange multi-hour shifts. We aggregate their schedules
into hourly role labor $h^{\mathrm{ref}}_{ir}$, the Human-Manager Reference
for evaluating predictions.

We consider two planning settings reflecting managers' routine lead times
for publishing staffing needs. \textbf{D+1} plans staffing for target day
$D$ after day $D-1$ closes, while \textbf{D+7} plans it after day $D-7$
closes. Both settings predict one target day at a time using only information
available at the planning origin. We predict hourly role requirements that
support subsequent business with fewer labor-hours than the Human-Manager
Reference. These requirements can serve as coverage targets for
established constrained shift-scheduling methods \citep{ernst2004staff},
with employee availability, shift rules, and preferences. Integrating and
evaluating this downstream step is future work.

\section{Benchmark Construction}
\label{sec:benchmark}

Our benchmark evaluates staffing without optimal labels using two collected
real-world datasets, an operational proxy, and joint support and labor metrics.

\subsection{Real-world operational records}

We collect business and staffing records from a restaurant chain and a
milk-tea chain, forming two datasets named \Restaurant{} and \MilkTea{},
respectively. Both contain manager-created schedules, revenue, and transaction
counts from 2026, aligned by store, hour, and role.
\Restaurant{} covers 13 stores over 6 months (January--June 2026)
and 5 roles: \emph{floor service},
\emph{store management}, \emph{kitchen preparation}, \emph{cooking}, and
\emph{kitchen management}. We use January--April for training, May for
validation, and June for testing.
\MilkTea{} covers 8 stores across 6 cities over 3 months (May--July 2026).
Staffing is recorded as a single aggregate role. Restaurant records business
hourly. For MilkTea we distribute revenue and transactions uniformly across
the hours of each recorded business period.
We use May--June for training, July 1--15 for validation,
and July 16--31 for testing.
Table~\ref{tab:datasets} summarizes the datasets and available calendar days
in each split. Of the 13 Restaurant stores, 12 have sufficient history for
model evaluation. Both datasets derive reference labor from manager-created schedules.
In Restaurant, each scheduled full-time employee contributes one
role-hour per operating hour (10:00--22:00), totaling 12 role-hours per
scheduled day; flexible workers retain their recorded intervals. MilkTea
uses recorded shift intervals without this expansion. This schedule-based
Reference is used consistently throughout the evaluation and case study,
including the savings denominator (Appendix~\ref{app:implementation}).

\begin{table}[!ht]
  \caption{Summary of the collected datasets.}
  \label{tab:datasets}
  \centering\small
  \setlength{\tabcolsep}{6pt}
  \begin{tabular}{@{}lcccl@{}}
    \toprule
    Dataset & Stores & Roles & Train / Val. / Test (days) & Open hours \\
    \midrule
    \Restaurant{} & 13 & 5 & 116 / 30 / 30 & 10:00--22:00 \\
    \MilkTea{} & 8 & 1 & 61 / 15 / 16 & 09:00--23:00 \\
    \bottomrule
  \end{tabular}
  \vspace{-2mm}
\end{table}

\subsection{Evaluating staffing without optimal labels}
\label{sec:benchmark-proxy}
\label{sec:benchmark-metrics}

Without optimal labels, we ask whether staffing matches manager-created
schedules' business support with fewer labor-hours. An operational proxy
links each role's labor to support, letting us compare plans on the same
hours and business outcomes.

\paragraph{From staffing to business support.}
For each role, we estimate how much revenue and how many transactions a
given number of role-hours can support. We pool historical observations
within each chain, assuming comparable productivity for the same normalized
role and nondecreasing support as its labor increases. These assumptions
and the complementary-role interpretation were informed by discussions
with the data providers' store managers and human-resources departments.
Pooling increases observations at each labor level. With sufficient
local history, a store-specific proxy can accommodate productivity differences.

Let $\mathcal A_r$ be the allowed role-hour levels for role $r$, retained
from Train with its minimum staffing level (floor) included. For each
positive level $b$, we collect business-active training hours assigned no
more than $b$ role-hours and take the $\alpha$-quantile of their revenue
and transactions separately. The support at level $a$ is the largest such
estimate over levels up to $a$:
\begin{equation}
  S_{rm}(a)=
  \max_{\substack{b\in\mathcal A_r\setminus\{0\}\\b\le a}}
  Q_\alpha\!\left(\{y_i^m:i\in\mathrm{Train},\
  y_i^{\txn}>0,\ r\in\mathcal R_s,\ h^{\mathrm{ref}}_{ir}\le b\}\right).
  \label{eq:support-frontier}
\end{equation}
Here $m\in\{\rev,\txn\}$ identifies the business signal, and $Q_\alpha$
is its empirical quantile. The outer maximum makes support nondecreasing
in labor. The proxy is fitted on Train and then held fixed.

We use P95 ($\alpha=.95$) to estimate busy-condition support without treating
historical peaks as routine targets. Peaks may reflect temporarily stretched
staffing rather than sustainable workloads. P95 leaves a margin relative to
the sample maximum, motivated by avoiding staff overload; it does not
guarantee manageable workloads. It summarizes observational business and staffing, not the
probability of avoiding overload. Appendices~\ref{sec:support-quantile-calibration}
and \ref{app:percentile-sensitivity} examine the percentile choice.

A store-hour is supported only if \emph{every required role} supports
\emph{both} observed business signals:
\begin{equation}
 z_i(\mathbf h_i)=\mathbf{1}[
 S_{rm}(h_{ir})\ge y_i^m\ \text{for all }r\in\mathcal R_s,\
 m\in\{\rev,\txn\}].
 \label{eq:joint-support-definition}
\end{equation}
For example, sufficient cooking labor cannot compensate for insufficient
floor-service labor. This criterion gives every staffing plan the same
operational proxy for evaluation; it does not establish actual service
capacity or imply that an hour failing the proxy had unserved customers.

\paragraph{Comparing support and labor.}
Let $\mathcal I$ be all evaluated store-hours and
$\mathcal I_+=\{i\in\mathcal I:y_i^{\txn}>0\}$ contain the
business-active hours. For staffing $\mathbf h$, we measure support over $\mathcal I_+$:
\begin{itemize}[nosep,leftmargin=*]
  \item $\boldsymbol{\operatorname{Support}_H(\mathbf h)}$ \textbf{(hours):}
  the fraction of supported hours, with equal weight for each.
  \item $\boldsymbol{\operatorname{Support}_R(\mathbf h)}$ \textbf{(revenue):}
  the share of revenue recorded in supported hours.
  \item $\boldsymbol{\operatorname{Support}_T(\mathbf h)}$ \textbf{(transactions):}
  the share of transactions recorded in supported hours.
\end{itemize}
For $k\in\{H,R,T\}$, these metrics can be written as
\begin{equation}
 \operatorname{Support}_k(\mathbf h)=
 \frac{\sum_{i\in\mathcal I_+}w_i^kz_i(\mathbf h_i)}
      {\sum_{i\in\mathcal I_+}w_i^k},
 \qquad w_i^H=1,\quad w_i^R=y_i^{\rev},\quad w_i^T=y_i^{\txn}.
 \label{eq:joint-support-metrics}
\end{equation}
R and T weight busy hours more than H. All require every role to
support both signals; R and T do not estimate partially fulfilled orders.
Chain-level scores do not guarantee support at every store.
About 80\% passing hours can cover only 60\% of business if failing
hours are busier; these scores do not measure served-demand fractions.

Total labor $L=\sum_{i\in\mathcal I}\sum_{r\in\mathcal R_s}h_{ir}$
includes all evaluated hours, even those with no transactions. We minimize
labor while matching or exceeding all three Human-Manager Reference support
scores. Let $\pi$ combine a model and its rule for converting predictions
to role-hours:
\begin{equation}
 \min_\pi L(\mathbf h^\pi)
 \quad\text{subject to}\quad
 \operatorname{Support}_k(\mathbf h^\pi)\ge c_k,\quad k\in\{H,R,T\}.
 \label{eq:risk-labor-objective}
\end{equation}
Here $c_k$ is the Reference score on the same evaluated hours.
An improvement requires meeting all three thresholds with less labor;
individual scores also show partial gains. Model calibration uses
Validation; Test Reference is used only for scoring.

\section{\method{}: Learning Staffing Requirements}
\label{sec:method}

\method{} constructs supervision from historical records to match manager-level
support with less labor. We motivate direct requirement learning, then
describe label construction and use with different backbones
(Figure~\ref{fig:overview}).

\subsection{From business prediction to staffing requirements}
\label{sec:prediction-staffing}

A straightforward approach forecasts revenue and transactions, then converts
them into staffing through the proxy. Metrics such as weighted absolute
percentage error (WAPE) assess business forecasts \citep{gneiting2011point},
not whether staffing meets manager-level support with less labor.
Lower prediction error need not satisfy this staffing objective.

To illustrate this distinction, we compare two business forecasting models:
Chronos-2, a pretrained time-series model used here without fine-tuning
\citep{ansari2025chronos2}, and N-HiTS, a neural forecasting model trained
on historical business records with mean absolute error (MAE) loss
\citep{challu2023nhits}. We convert both models' revenue and transaction
forecasts into staffing with the same proxy.

Table~\ref{tab:wape-counterexample} reports their Restaurant day-ahead
Validation results before staffing calibration. This illustration is
separate from the five-seed quantile experiments in Section~\ref{sec:experiments}. Chronos-2 zero-shot has
lower revenue and transaction WAPE than N-HiTS MAE, but falls below the manager's H/R/T support
scores. N-HiTS MAE meets all three thresholds while reducing labor by
24.67\%. Chronos-2 saves more labor but fails the support criterion,
illustrating the mismatch between forecast accuracy and the staffing objective.

\begin{table}[!htbp]
  \vspace{-1mm}
  \caption{Lower business prediction error need not meet manager-level support.
  Restaurant day-ahead Validation with uncalibrated business forecasts.
  WAPE reports revenue/transaction error (\%); Support reports H/R/T (\%).
  $\Delta L$ is the labor change from Reference (\%). Bold marks lower error
  or higher support among the two learned forecasts.}
  \label{tab:wape-counterexample}
  \centering\small
  \begin{tabular}{@{}lccc@{}}
    \toprule
    Method & WAPE (Rev./Txn.) & Support (H/R/T) & $\Delta L$ (\%) \\
    \midrule
    Human-Manager & --- & 81.05/59.84/60.68 & 0.00 \\
    Chronos-2 zero-shot & \textbf{27.26/20.31} & 75.76/50.38/54.75 & $-37.86$ \\
    N-HiTS MAE & 33.71/24.33 & \textbf{84.15/65.37/68.77} & $-24.67$ \\
    \bottomrule
  \end{tabular}
  \vspace{-3mm}
\end{table}

This motivates learning requirements directly. Historical business is already
observed, so \method{} converts it into required role-hours through the same
proxy \emph{before} training. Required labor becomes the prediction target.
We next define these labels and their use with different backbones.

\subsection{Constructing staffing requirement labels}
\label{sec:requirement-labels}

For each historical store-hour $i$ and required role $r$, we find the
smallest allowed labor level that supports both the observed revenue and
transaction count:
\begin{equation}
 d_{ir}=\min\{a\in\mathcal A_r:
 S_{rm}(a)\ge y_i^m\text{ for both }m\in\{\rev,\txn\}\}.
 \label{eq:inverse}
\end{equation}
This gives a staffing requirement label $d_{ir}$ in role-hours. For example,
if transactions require 2 role-hours and revenue requires 3 for the same
role, its label is 3: both signals must be supported
(Figure~\ref{fig:overview}, middle). If no allowed level suffices, we assign
a label above the role's maximum to mark unsupported business within this range
(Appendix~\ref{app:implementation}).

Because support is nondecreasing in labor, any allowed level at or above
$d_{ir}$ supports both signals, while a smaller level does not:
\begin{equation}
 S_{rm}(h_{ir})\ge y_i^m\ \text{for both }m
 \quad\Longleftrightarrow\quad h_{ir}\ge d_{ir}.
 \label{eq:requirement-equivalence}
\end{equation}
The label therefore preserves the proxy's support decision while discarding
business variation that leaves the required labor unchanged. Since labor
adds across complementary roles, choosing each role's minimum yields the
least total labor that supports the hour under the proxy, whenever such a
staffing plan exists. These labels express requirements under the proxy,
without treating the manager's historical assignments as optimal.

\subsection{Learning requirements with different backbones}
\label{sec:requirement-learning}

\method{} supplies training pairs $(x_i,d_{ir})$, where $x_i$ contains
information available at the planning origin, including past business,
past staffing, and calendar features. A backbone learns to predict required
role-hours directly, written as $\widehat d_{ir}=f_{\theta,r}(x_i)$.
Historical labels use target-day business, unavailable at planning time;
target-day manager schedules are never inputs.

Label construction is independent of the backbone and training loss.
We use the same labels to train models from scratch or fine-tune pretrained
models. At both horizons, the calibration procedure in
Section~\ref{sec:protocol} maps predictions to allowed role-hours.

\section{Experiments}
\label{sec:experiments}
\label{sec:results}

We test whether \method{} helps models match human-manager business support
with fewer labor-hours across backbones trained from scratch and fine-tuned
pretrained models. Comparisons use both collected datasets and planning
horizons; an hourly case study shows how staffing changes save labor.

\subsection{Experimental setup}
\label{sec:protocol}

\paragraph{Datasets and planning settings.}
We use the chronological splits of Restaurant and MilkTea described in
Section~\ref{sec:benchmark}, forecasting staffing at observed stores
1 day (D+1) and 7 days (D+7) ahead. Both horizons are evaluated on the same
target hours using only information available at their planning origins.
Models fit Train for Validation and refit Train plus Validation for Test;
the operational proxy remains fixed after fitting on Train.

\paragraph{Matched supervision.}
We assess the labels through three supervision frameworks per backbone:
\begin{itemize}[nosep,leftmargin=*]
 \item \textbf{Staffing supervision:} learn manager role-hours; map predictions to allowed staffing.
 \item \textbf{Business + proxy:} forecast revenue and transactions; invert the same proxy for minimum staffing.
 \item \textbf{\method{}:} predict proxy-derived requirements and map to allowed staffing.
\end{itemize}
Within each backbone, all three methods use the same business and staffing
histories, calendar features, and training budget. Comparing \method{} with
staffing supervision isolates the effect of replacing historical assignments
with inferred requirements. Business + proxy uses the proxy to convert
business forecasts into staffing at inference time. \method{} uses the same
proxy to convert observed business into training labels.

\paragraph{Backbones.}
We evaluate
XGBoost \citep{chen2016xgboost}, MLP, residual MLP (ResMLP),
N-HiTS \citep{challu2023nhits}, TiDE \citep{das2023tide}, and
fine-tuned Chronos-2 \citep{ansari2025chronos2}, covering trees, neural
models trained from scratch, and a pretrained time-series model.

\paragraph{Common training and calibration.}
\label{sec:policy-calibration}
All frameworks use the same quantile-regression objective
\citep{koenker1978regression}. Validation calibration selects the prediction
settings that minimize labor while meeting all three Human-Manager Reference
support thresholds, following Equation~\ref{eq:risk-labor-objective}.
These settings remain fixed for Test, and predictions are converted to
allowed role-hour levels.
Appendix~\ref{app:implementation} specifies the matched controls and calibration.

\paragraph{Reporting.}
We compare backbones using Reference-normalized support and labor saving:
\begin{equation}
 C_{\min}=\min_{k\in\{H,R,T\}}
 \frac{\operatorname{Support}_k(\mathbf h)}
      {\operatorname{Support}_k(\mathbf h^{\mathrm{ref}})},
 \qquad \mathrm{Saved}=1-\frac{L(\mathbf h)}{L(\mathbf h^{\mathrm{ref}})}.
 \label{eq:coverage-attainment}
\end{equation}
An improvement requires $C_{\min}\ge1$ and positive Saved: all three
Reference support thresholds are met with less labor. We compute both
metrics per seed and report their mean and sample standard deviation over
five seeds. We report mean attainment when both mean $C_{\min}\ge1$
and mean Saved $>0$. Appendix~\ref{app:extended} reports the individual
support metrics and the number of seeds that meet both conditions.

\subsection{Does \method{} improve staffing?}

Table~\ref{tab:supervision-main} compares supervision methods on 24 settings
(six backbones, two chains, and two horizons). \method{} meets mean Reference
support with lower mean labor in 20 settings, Business + proxy in 13, and
Staffing supervision in five.

\begin{table}[!ht]
 \caption{Support and labor savings at P95. Entries are Test means
 $\pm$ sample SD (\%) over five seeds. $C_{\min}$ is the lowest of the
 hour, revenue, and transaction support ratios to Reference. Saved is the
 relative labor reduction. Blue marks mean $C_{\min}>100\%$ and the
 associated savings. Bold marks the highest mean $C_{\min}$ and the
 highest mean savings among shaded pairs in each row. Highlighting uses
 unrounded values.}
 \label{tab:supervision-main}
 \centering\small
 \setlength{\tabcolsep}{4pt}
 \begin{tabular}{@{}llrrrrrr@{}}
\toprule
& & \multicolumn{2}{c}{Staffing target} & \multicolumn{2}{c}{Business + proxy} & \multicolumn{2}{c}{\method{}} \\
Backbone & Lead & $C_{\min}\uparrow$ & Saved$\uparrow$ & $C_{\min}\uparrow$ & Saved$\uparrow$ & $C_{\min}\uparrow$ & Saved$\uparrow$ \\
\midrule
\multicolumn{2}{l}{Human-Manager Reference} & 100.0 & 0.0 & 100.0 & 0.0 & 100.0 & 0.0 \\
\midrule
\multicolumn{8}{@{}l}{\textbf{Restaurant}} \\
\multicolumn{8}{@{}l}{\textit{Tree-based models}} \\
XGBoost & D+1 & 93.0$\pm$0.5 & 8.5$\pm$0.2 & 98.4$\pm$1.2 & 33.6$\pm$0.5 & \textbf{100.0}$\pm$0.2 & 31.0$\pm$0.2 \\
 & D+7 & 94.2$\pm$0.4 & 6.0$\pm$0.1 & 97.1$\pm$0.6 & 34.1$\pm$0.2 & \textbf{98.6}$\pm$0.6 & 31.9$\pm$0.1 \\
\cmidrule(lr){1-8}
\multicolumn{8}{@{}l}{\textit{Neural models trained from scratch}} \\
MLP & D+1 & 94.7$\pm$0.5 & 7.4$\pm$0.4 & 99.9$\pm$0.2 & 31.6$\pm$0.8 & \cellcolor{blue!10}\textbf{101.0}$\pm$0.4 & \cellcolor{blue!10}\textbf{28.8}$\pm$0.7 \\
 & D+7 & 94.0$\pm$0.5 & 6.8$\pm$1.0 & \cellcolor{blue!10}100.1$\pm$1.6 & \cellcolor{blue!10}\textbf{31.4}$\pm$1.0 & \cellcolor{blue!10}\textbf{100.9}$\pm$0.3 & \cellcolor{blue!10}29.3$\pm$0.7 \\
\cmidrule(lr){1-8}
ResMLP & D+1 & 94.5$\pm$0.4 & 7.2$\pm$0.3 & 98.1$\pm$1.7 & 33.2$\pm$0.9 & \cellcolor{blue!10}\textbf{101.0}$\pm$1.3 & \cellcolor{blue!10}\textbf{29.1}$\pm$1.1 \\
 & D+7 & 92.3$\pm$1.2 & 8.2$\pm$0.9 & 100.0$\pm$1.1 & 31.0$\pm$1.0 & \cellcolor{blue!10}\textbf{101.1}$\pm$0.5 & \cellcolor{blue!10}\textbf{28.0}$\pm$0.8 \\
\cmidrule(lr){1-8}
N-HiTS & D+1 & 89.2$\pm$3.3 & 16.8$\pm$2.8 & 96.9$\pm$3.5 & 32.3$\pm$2.7 & \cellcolor{blue!10}\textbf{102.9}$\pm$0.7 & \cellcolor{blue!10}\textbf{26.7}$\pm$1.2 \\
 & D+7 & 89.1$\pm$3.3 & 16.8$\pm$2.9 & 94.4$\pm$4.5 & 33.8$\pm$2.9 & \cellcolor{blue!10}\textbf{102.2}$\pm$0.8 & \cellcolor{blue!10}\textbf{27.1}$\pm$1.7 \\
\cmidrule(lr){1-8}
TiDE & D+1 & \textbf{99.9}$\pm$1.0 & 3.4$\pm$4.2 & 99.3$\pm$3.4 & 37.4$\pm$2.9 & 99.8$\pm$0.0 & 2.1$\pm$2.1 \\
 & D+7 & \cellcolor{blue!10}\textbf{100.2}$\pm$0.4 & \cellcolor{blue!10}\textbf{2.9}$\pm$4.2 & 99.3$\pm$3.9 & 37.1$\pm$2.4 & 99.8$\pm$0.0 & 2.1$\pm$2.1 \\
\cmidrule(lr){1-8}
\multicolumn{8}{@{}l}{\textit{Pretrained models with full fine-tuning}} \\
Chronos-2 & D+1 & 99.4$\pm$0.5 & -1.8$\pm$0.9 & \cellcolor{blue!10}101.1$\pm$2.7 & \cellcolor{blue!10}\textbf{26.6}$\pm$2.7 & \cellcolor{blue!10}\textbf{104.8}$\pm$1.9 & \cellcolor{blue!10}2.0$\pm$5.9 \\
 & D+7 & \cellcolor{blue!10}100.0$\pm$0.9 & \cellcolor{blue!10}-2.3$\pm$1.4 & 98.1$\pm$3.9 & 30.1$\pm$2.9 & \cellcolor{blue!10}\textbf{105.2}$\pm$2.4 & \cellcolor{blue!10}\textbf{1.0}$\pm$6.9 \\
\midrule
\multicolumn{8}{@{}l}{\textbf{MilkTea}} \\
\multicolumn{8}{@{}l}{\textit{Tree-based models}} \\
XGBoost & D+1 & 99.7$\pm$0.6 & 7.2$\pm$0.5 & \cellcolor{blue!10}103.2$\pm$0.3 & \cellcolor{blue!10}\textbf{35.8}$\pm$1.4 & \cellcolor{blue!10}\textbf{104.3}$\pm$0.5 & \cellcolor{blue!10}29.9$\pm$1.3 \\
 & D+7 & 99.3$\pm$0.2 & 9.7$\pm$0.4 & \cellcolor{blue!10}102.1$\pm$0.7 & \cellcolor{blue!10}\textbf{37.3}$\pm$1.0 & \cellcolor{blue!10}\textbf{102.6}$\pm$0.2 & \cellcolor{blue!10}31.7$\pm$1.0 \\
\cmidrule(lr){1-8}
\multicolumn{8}{@{}l}{\textit{Neural models trained from scratch}} \\
MLP & D+1 & 99.6$\pm$0.3 & 7.2$\pm$1.0 & \cellcolor{blue!10}104.8$\pm$0.3 & \cellcolor{blue!10}\textbf{25.9}$\pm$1.9 & \cellcolor{blue!10}\textbf{106.2}$\pm$0.2 & \cellcolor{blue!10}0.8$\pm$1.3 \\
 & D+7 & 99.3$\pm$0.7 & 11.8$\pm$2.5 & \cellcolor{blue!10}104.5$\pm$0.3 & \cellcolor{blue!10}\textbf{27.8}$\pm$0.6 & \cellcolor{blue!10}\textbf{105.4}$\pm$0.4 & \cellcolor{blue!10}3.5$\pm$2.0 \\
\cmidrule(lr){1-8}
ResMLP & D+1 & 95.5$\pm$0.8 & 17.8$\pm$1.8 & \cellcolor{blue!10}100.7$\pm$2.2 & \cellcolor{blue!10}\textbf{33.2}$\pm$5.0 & \cellcolor{blue!10}\textbf{104.6}$\pm$0.5 & \cellcolor{blue!10}16.4$\pm$1.9 \\
 & D+7 & 97.5$\pm$1.1 & 13.4$\pm$3.9 & 91.1$\pm$2.9 & 44.4$\pm$2.8 & \cellcolor{blue!10}\textbf{102.8}$\pm$0.5 & \cellcolor{blue!10}\textbf{20.1}$\pm$2.0 \\
\cmidrule(lr){1-8}
N-HiTS & D+1 & \cellcolor{blue!10}100.2$\pm$0.7 & \cellcolor{blue!10}2.7$\pm$3.2 & \cellcolor{blue!10}\textbf{105.2}$\pm$0.5 & \cellcolor{blue!10}24.7$\pm$1.5 & \cellcolor{blue!10}104.1$\pm$0.9 & \cellcolor{blue!10}\textbf{28.8}$\pm$2.6 \\
 & D+7 & \cellcolor{blue!10}100.5$\pm$1.0 & \cellcolor{blue!10}4.2$\pm$3.7 & \cellcolor{blue!10}\textbf{105.6}$\pm$0.2 & \cellcolor{blue!10}20.9$\pm$1.0 & \cellcolor{blue!10}103.7$\pm$0.6 & \cellcolor{blue!10}\textbf{29.1}$\pm$2.5 \\
\cmidrule(lr){1-8}
TiDE & D+1 & 98.3$\pm$3.0 & 11.0$\pm$3.6 & \cellcolor{blue!10}\textbf{101.9}$\pm$0.2 & \cellcolor{blue!10}\textbf{48.0}$\pm$0.8 & \cellcolor{blue!10}101.3$\pm$1.4 & \cellcolor{blue!10}2.9$\pm$2.2 \\
 & D+7 & \cellcolor{blue!10}101.0$\pm$0.4 & \cellcolor{blue!10}7.3$\pm$0.8 & \cellcolor{blue!10}101.5$\pm$1.5 & \cellcolor{blue!10}\textbf{49.7}$\pm$1.9 & \cellcolor{blue!10}\textbf{101.5}$\pm$2.0 & \cellcolor{blue!10}2.8$\pm$1.9 \\
\cmidrule(lr){1-8}
\multicolumn{8}{@{}l}{\textit{Pretrained models with full fine-tuning}} \\
Chronos-2 & D+1 & 99.7$\pm$0.6 & 5.3$\pm$2.0 & \cellcolor{blue!10}\textbf{103.0}$\pm$1.1 & \cellcolor{blue!10}\textbf{29.9}$\pm$2.5 & \cellcolor{blue!10}101.4$\pm$1.3 & \cellcolor{blue!10}20.5$\pm$4.4 \\
 & D+7 & \cellcolor{blue!10}100.5$\pm$1.0 & \cellcolor{blue!10}3.2$\pm$4.4 & \cellcolor{blue!10}\textbf{103.6}$\pm$1.4 & \cellcolor{blue!10}\textbf{28.3}$\pm$4.1 & \cellcolor{blue!10}102.0$\pm$1.2 & \cellcolor{blue!10}20.7$\pm$4.5 \\
\bottomrule
\end{tabular}

 \vspace{-1mm}
\end{table}

\paragraph{Learning requirements versus historical assignments.}
With MLP, ResMLP, N-HiTS, and fine-tuned Chronos-2, \method{} meets mean
Reference support with less labor on both chains at both horizons.
Staffing supervision falls short of mean Reference support in all eight
MLP and ResMLP settings. With N-HiTS it meets the thresholds on MilkTea,
but saves only 2.7\% and 4.2\% of labor at D+1 and D+7, compared with
28.8\% and 29.1\% for \method{}.

\paragraph{Learning requirements versus forecasting business.}
On Restaurant, N-HiTS with Business + proxy saves more labor than
\method{} but misses mean Reference support at both horizons.
\method{} meets support while saving 26.7\% and 27.1\% at D+1 and D+7.
On MilkTea both meet support, and \method{} saves more labor than
Business + proxy at both horizons. The advantage depends on the
backbone. For example, on MilkTea, Business + proxy saves more than
\method{} with MLP, ResMLP, TiDE, and Chronos-2 at D+1.
On Restaurant, \method{} falls short of mean Reference support at both
horizons with XGBoost and TiDE. The XGBoost D+1 value is 99.997\%
before rounding to one decimal place.

\paragraph{Reliability across seeds.}
With N-HiTS, \method{} meets all three Reference support thresholds with
less labor in all 20 runs ($2$ chains $\times$ $2$ horizons $\times$ $5$
seeds). The sample SD of savings ranges from 1.2 to 2.6 percentage points
across the four settings. MLP and ResMLP each succeed in 19 of 20 runs,
and Chronos-2 succeeds in 17 (Appendix~\ref{app:extended}). These counts
describe variation across training seeds on the same historical splits.

\paragraph{The MilkTea MLP tradeoff.}
Both approaches meet mean Reference support, but Business + proxy saves
25.9\%/27.8\% of labor at D+1/D+7 compared with 0.8\%/3.5\% for \method{}.
The shared calibration must satisfy the Validation thresholds for all
ten seed--horizon combinations. Fixing Business + proxy to $q=.95$ still
yields 16.4\%/14.3\% savings. Calibrating each seed and horizon separately
increases D+7 savings for \method{} to 24.4\% with $C_{\min}=103.2\%$,
while Business + proxy falls below Reference support
($C_{\min}=96.8\%$). Appendix~\ref{app:calibration-analysis} reports the
Validation selections and Test outcomes.

\paragraph{Sensitivity to the proxy percentile.}
Table~\ref{tab:sensitivity-main} compares N-HiTS and MLP at P90 and P97.5.
Each Train-fitted proxy defines the labels, business-to-staffing conversion,
calibration, and evaluation. We retrain \method{} and recalibrate all methods
on Validation before scoring Test. The action grid and evidence threshold
stay fixed.

Across these 16 settings, \method{} improves mean $C_{\min}$ over Staffing
supervision in all 16 and mean savings in 14. It meets mean Reference
support with positive savings in 13. All three shortfalls occur on
Restaurant. On MilkTea, N-HiTS with \method{} saves more labor than
Business + proxy at P90 and less at P97.5, with both meeting mean support.
Appendix~\ref{app:percentile-sensitivity} gives the full results.

\begin{table}[!t]
\caption{Requirement supervision beyond P95.
Test means (\%, 5 seeds) at P90 and P97.5. Shading and bold follow
Table~\ref{tab:supervision-main}; Appendix~\ref{app:percentile-sensitivity}
reports the corresponding sample SDs. For P95, see Table~\ref{tab:supervision-main}.}
\label{tab:sensitivity-main}
\centering\small
\setlength{\tabcolsep}{3pt}
\renewcommand{\arraystretch}{1.05}
\begin{tabular*}{\linewidth}{@{\extracolsep{\fill}}llrrrrrr@{}}
\toprule
& & \multicolumn{2}{c}{Staffing target} & \multicolumn{2}{c}{Business + proxy} & \multicolumn{2}{c}{\method{}} \\
\cmidrule(lr){3-4}\cmidrule(lr){5-6}\cmidrule(lr){7-8}
Backbone & Lead & $C_{\min}\uparrow$ & Saved$\uparrow$ & $C_{\min}\uparrow$ & Saved$\uparrow$ & $C_{\min}\uparrow$ & Saved$\uparrow$ \\
\midrule
\multicolumn{8}{@{}l}{\textbf{P90 / Restaurant}} \\
N-HiTS & D+1 & 86.6 & 17.9 & 99.1 & 23.5 & \cellcolor{blue!10}\textbf{103.7} & \cellcolor{blue!10}\textbf{22.6} \\
N-HiTS & D+7 & 86.5 & 18.0 & 96.9 & 25.1 & \cellcolor{blue!10}\textbf{102.5} & \cellcolor{blue!10}\textbf{23.3} \\
MLP & D+1 & 92.5 & 9.1 & 99.5 & 22.3 & \textbf{100.0} & 25.1 \\
MLP & D+7 & 92.3 & 8.6 & \cellcolor{blue!10}\textbf{101.3} & \cellcolor{blue!10}21.8 & \cellcolor{blue!10}100.4 & \cellcolor{blue!10}\textbf{25.8} \\
\midrule
\multicolumn{8}{@{}l}{\textbf{P90 / MilkTea}} \\
N-HiTS & D+1 & 98.0 & 3.3 & \cellcolor{blue!10}\textbf{105.5} & \cellcolor{blue!10}3.0 & \cellcolor{blue!10}105.0 & \cellcolor{blue!10}\textbf{12.9} \\
N-HiTS & D+7 & 97.9 & 4.8 & \cellcolor{blue!10}\textbf{106.7} & \cellcolor{blue!10}-1.4 & \cellcolor{blue!10}106.4 & \cellcolor{blue!10}\textbf{9.6} \\
MLP & D+1 & 96.8 & 13.1 & \cellcolor{blue!10}\textbf{105.9} & \cellcolor{blue!10}\textbf{2.5} & \cellcolor{blue!10}105.5 & \cellcolor{blue!10}1.9 \\
MLP & D+7 & 94.4 & 19.8 & \cellcolor{blue!10}\textbf{105.6} & \cellcolor{blue!10}\textbf{3.7} & \cellcolor{blue!10}104.8 & \cellcolor{blue!10}2.0 \\
\midrule
\multicolumn{8}{@{}l}{\textbf{P97.5 / Restaurant}} \\
N-HiTS & D+1 & 90.9 & 19.0 & 95.1 & 40.0 & \textbf{98.9} & 34.5 \\
N-HiTS & D+7 & 91.2 & 19.3 & 93.2 & 41.1 & \textbf{96.6} & 36.2 \\
MLP & D+1 & 94.0 & 11.7 & 99.5 & 38.4 & \cellcolor{blue!10}\textbf{100.7} & \cellcolor{blue!10}\textbf{34.5} \\
MLP & D+7 & 93.3 & 11.3 & 99.4 & 38.4 & \cellcolor{blue!10}\textbf{100.8} & \cellcolor{blue!10}\textbf{34.0} \\
\midrule
\multicolumn{8}{@{}l}{\textbf{P97.5 / MilkTea}} \\
N-HiTS & D+1 & 98.8 & 8.9 & \cellcolor{blue!10}102.8 & \cellcolor{blue!10}\textbf{36.2} & \cellcolor{blue!10}\textbf{102.9} & \cellcolor{blue!10}25.6 \\
N-HiTS & D+7 & 98.2 & 10.4 & \cellcolor{blue!10}103.0 & \cellcolor{blue!10}\textbf{32.3} & \cellcolor{blue!10}\textbf{103.2} & \cellcolor{blue!10}25.4 \\
MLP & D+1 & 98.2 & 11.5 & \cellcolor{blue!10}102.6 & \cellcolor{blue!10}\textbf{29.3} & \cellcolor{blue!10}\textbf{102.9} & \cellcolor{blue!10}23.3 \\
MLP & D+7 & 97.2 & 14.9 & \cellcolor{blue!10}\textbf{102.8} & \cellcolor{blue!10}\textbf{31.4} & \cellcolor{blue!10}102.2 & \cellcolor{blue!10}26.3 \\
\bottomrule
\end{tabular*}

\end{table}

\subsection{Case study: hourly staffing decisions}
\label{sec:staffing-case-study}

\begin{figure}[!t]
  \centering
  \includegraphics[width=\linewidth]{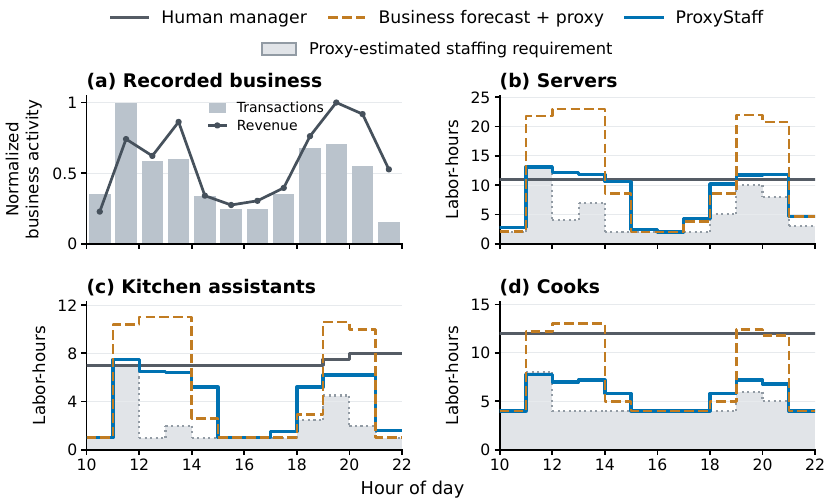}
  \par
  \caption{Restaurant case (June 26, 2026).
  (a) Transactions and revenue normalized to their respective daily maxima
  for confidentiality. (b--d) Mean hourly labor over five seeds for
  servers, kitchen assistants, and cooks, with N-HiTS at D+1. Gray shading marks
  requirements from realized business under the proxy; its upper boundary
  is the support threshold. Store-hour support requires all five roles,
  including the two management roles not shown.}
  \label{fig:staffing-cases}
\end{figure}

We selected the Restaurant store-day in Figure~\ref{fig:staffing-cases}
because one run saved labor while supporting every hour. The curves show
mean D+1 staffing across five N-HiTS seeds. We evaluate support for each
run because the mean can hide a shortfall.

At 11:00, the recorded schedule assigns 11 server-hours against a
proxy requirement of 13. \method{} assigns 13.1 on average, yet two
runs fall short at that hour. During quieter periods, the model reduces
service and kitchen labor. Across all five roles, mean daily labor is
271.7 hours for \method{}, 354.2 for Business + proxy, and 434.5 for
Reference. This corresponds to savings of 37.5\% relative to Reference
and 23.3\% relative to Business + proxy.

\method{} supports every hour in three of five runs and Business + proxy
in four. Reference supports 11 of 12 hours. This example illustrates
the tradeoff on one selected day. Table~\ref{tab:supervision-main}
reports results across stores and days.

\section{Related Work}

\paragraph{Staffing under demand uncertainty.}
Staffing models address assignment constraints \citep{ernst2004staff},
multi-period service and congestion
\citep{thompson1993multiperiod,green2001sipp}, demand uncertainty
\citep{gurvich2010uncertain}, and load-dependent productivity
\citep{smirnov2020labor}. Warehouse staffing also uses offline reinforcement
learning with simulator-based evaluation \citep{kujanpaa2026learning}.
We study how paired business and scheduling records can supervise staffing
without optimal schedules or detailed service trajectories. Our two collected
datasets provide a benchmark for jointly evaluating business support and labor
use under a common operational proxy.

\paragraph{Learning from imperfect records.}
Beyond action imitation \citep{hussein2017imitation}, T-REX learns rewards
from ranked demonstrations \citep{brown2019trex}; DemoDICE combines expert
and imperfect demonstrations \citep{kim2022demodice}. \method{} requires
neither rankings nor an identified expert subset. Building on conditional-quantile
frontiers \citep{aragon2005frontier}, it estimates operational support across
complementary roles and business signals. Its inverse supplies staffing
requirement labels for learning from records without imitating managers' assignments.

\paragraph{Decision-aligned supervision.}
Decision-focused learning aligns prediction with decision quality
\citep{donti2017task,mandi2024decision} through decision-error surrogates
\citep{elmachtoub2022smart}, differentiable optimization
\citep{amos2017optnet,agrawal2019layers,wilder2019melding}, or learned losses
\citep{shah2022lodl,mandi2022ranking}.
\method{} pursues this alignment through label construction: it converts
observed business into staffing requirements before training. Standard prediction
losses then operate in role-hours without differentiating through a staffing
optimizer; the supervision remains independent of backbone architecture.

\paragraph{Temporal models.}
N-BEATS basis expansions \citep{oreshkin2020nbeats}, PatchTST
patching \citep{nie2023patchtst}, and TimesFM pretraining \citep{das2024timesfm}
advance forecasting architectures. \method{} complements these advances
through supervision targets usable with models trained from scratch or
fine-tuned, evaluated under matched conditions.

\section{Conclusion and Future Work}

We introduced \method{} to learn staffing requirements from
operational records without assuming optimal historical assignments.
Experiments show improved support--labor performance under the proxy
for multiple backbones on two chains.
The method relies on complementary roles and comparable productivity
across stores. Its applicability outside food service remains untested.

Independent service, workload, and income measurements are
unavailable. Prospective validation of these outcomes, feasible shift
construction, and extensions to substitutable roles remain future work.
Shift constraints may reduce savings \citep{ernst2004staff}; fewer paid
hours alone do not establish improved worker welfare.

\label{last-main-page}
\section*{Ethics statement}

Labor optimization can increase work intensity, queues, or income
instability even when a proxy reports improvement. We therefore evaluate
support alongside labor and distinguish observational support from
service capacity or worker well-being. The inputs contain anonymized
store identifiers and no employee identities; raw mappings and credentials
are excluded. Commercial disclosure and data licensing govern release.

Deployment requires human oversight and constraints absent from this
hourly requirement study, including breaks, minimum paid time, role
qualifications, worker preferences, and predictable income.
Independent service and worker-outcome monitoring should precede staffing
changes. An observational proxy alone should not trigger removal of
scheduled workers.

\section*{AI use statement}

The authors led the research, provided the core ideas, domain assumptions,
and data, and directed the methodological decisions. Generative AI tools
assisted with refining the mathematical formulation and experimental design,
data preparation, implementation, result analysis, literature review, and
manuscript and figure preparation. AI-assisted code and numerical results
were checked through tests and reproducible evaluations. The authors take
responsibility for the final content.

\section*{Reproducibility statement}

We will provide code, experiment configurations, per-seed results, and
information on how to access both anonymized datasets at
\mbox{\url{https://github.com/linggongdaka/proxy_staff}}.

\section*{Acknowledgments}
We thank Lygo for providing the data and Owen He for helpful discussions.

\makeatletter
\g@addto@macro\UrlBreaks{\do\0\do\1\do\2\do\3\do\4\do\5\do\6\do\7\do\8\do\9}
\makeatother
\Urlmuskip=0mu plus 1mu
\bibliographystyle{iclr2027_conference}
\bibliography{bib/references}

\appendix
\section{Why Use P95 Rather Than Historical Peaks?}
\label{app:proxy-audits}
\label{sec:support-quantile-calibration}

The proxy requires at least 400 cumulative business-active observations
for each retained positive role-hour level and sets $S_{rm}(0)=0$.
Support is stepwise between allowed levels. The Train-fitted proxy remains
fixed during model calibration and evaluation.

We audit candidate percentiles on held-out months \emph{within Train}:
January--March to April for Restaurant and May to June for MilkTea, using
the same action grid and evidence threshold. Table~\ref{tab:support-quantile-calibration}
evaluates the manager's recorded Reference labor against the corresponding
realized business, not a learned policy. Appendix~\ref{app:percentile-sensitivity} evaluates the learned policies.

A larger $\alpha$ credits the same labor with more business and is therefore
more permissive. It is neither a joint-support probability nor a comfort
label. Compared with the historical maximum, a lower percentile leaves a
buffer: whenever both inverses exist on the same grid, P95 requests at
least as much labor as P100 for the same target.

\begin{table}[H]
  \caption{Reference support on held-out Train months. H, R and T are the percentages
  of hours, revenue and transactions supported across all roles. Bold marks P95.}
  \label{tab:support-quantile-calibration}
  \centering\small
  \renewcommand{\arraystretch}{1.10}
  \begin{tabular*}{\linewidth}{@{\extracolsep{\fill}}lrrrrrr@{}}
    \toprule
    & \multicolumn{3}{c}{\Restaurant{}} & \multicolumn{3}{c}{\MilkTea{}} \\
    \cmidrule(lr){2-4}\cmidrule(l){5-7}
    Percentile $\alpha$ & H & R & T & H & R & T \\
    \midrule
    P70 & 49.2 & 20.3 & 22.0 & 53.2 & 30.4 & 30.3 \\
    P80 & 58.7 & 30.0 & 31.1 & 60.3 & 38.9 & 39.1 \\
    P90 & 71.8 & 48.1 & 47.6 & 70.2 & 54.5 & 55.2 \\
    \textbf{P95} & \textbf{81.4} & \textbf{64.5} & \textbf{64.0} &
    \textbf{75.8} & \textbf{65.6} & \textbf{66.1} \\
    P100 & 95.4 & 98.0 & 97.5 & 81.7 & 83.1 & 83.3 \\
    \bottomrule
  \end{tabular*}
  \vspace{-2mm}
\end{table}

P70--P90 classify much of Reference business as unsupported. We use P95
as a more permissive routine-support convention without relying on sample
maxima. Held-out P100 remains below 100\% because
later business can exceed earlier support estimates or labor can fall below
the retained action levels.

\section{Implementation and Reproducibility}
\label{app:implementation}

We use seeds 20260821--20260825 and an NVIDIA V100. Within each backbone,
all methods share inputs, training budgets and prediction quantiles.
The target determines the output dimension.

\paragraph{Planning origins.}
Excluding the first seven days of each evaluation split aligns D+1 and D+7.
Restaurant has 3,312 store-hours in each evaluation split. MilkTea has
882 in Validation and 1,008 in Test. Histories end at the planning
origin. Only calendar features are known for the target day. We fit on Train,
select calibration parameters on Validation and freeze them for Test.
We refit models on Train plus Validation. The proxy uses Train only.
We report retrospective backtests because earlier experiments examined
the same Test periods.

\paragraph{Reference labor.}
These schedules determine support and savings. They do not measure
attendance. Restaurant counts 12 hours (10:00--22:00) per scheduled full-time
worker. For flexible workers and MilkTea staff, we use shifts within
operating hours. Restaurant sets one-hour floors for store management,
kitchen management and kitchen preparation. MilkTea replaces zero labor
with one role-hour in 372 store-hours.

\paragraph{Calibration.}
\label{app:training-objectives}
\label{app:calibration}
We train with pinball loss \citep{koenker1978regression} at
$q\in\{.5,.7,.85,.95\}$. For each $q$, 32 bisection steps in $[0,8]$
find the smallest scale meeting all Validation thresholds across both
horizons and five seeds. For each chain, proxy percentile, backbone and
method, we select the feasible pair minimizing mean relative labor.
Business + proxy scales forecasts before inversion. The other methods
scale predicted hours and round up to allowed levels.

\paragraph{Boundary cases.}
We retain all observations without winsorization. One Restaurant Validation
hour (May 22, 2026, 21:00--22:00 UTC+8) had net revenue of $-42.3$.
The store suggested a refund as the likely cause. The proxy treats negative
revenue as zero workload. Predictions are nonnegative. Roles without
floors allow zero staffing, including in MilkTea. If no action suffices,
the label is $\max\mathcal A_r+1$ and staffing is capped at $\max\mathcal A_r$.

\paragraph{Beyond food service.}
A warehouse could pair hourly order and item counts with picking and
packing hours if both roles are essential, labor is additive within roles
and support is nondecreasing in labor. Pooling assumes comparable
productivity across sites. We have not tested this application.

\section{Individual Support Metrics and Seed-Level Attainment}
\label{app:extended}

With \method{}, N-HiTS succeeds in all 20 runs
(Tables~\ref{tab:restaurant-absolute} and~\ref{tab:milktea-absolute}).
On Restaurant, ResMLP misses support once at D+1 and Chronos-2 exceeds
Reference labor once per horizon. On MilkTea at D+1, MLP exceeds
Reference labor once and Chronos-2 misses support once.

For N-HiTS with \method{} at P95, a rerun with the same seeds yielded
different savings estimates from an earlier experiment. We could not
trace the difference without the original predictions and calibration files.

\begin{table}[H]
 \caption{Restaurant at P95. H/R/T are five-seed mean support (\%).
 Labor is mean $\pm$ SD in thousands of role-hours. Bold marks highest
 $C_{\min}$, lowest labor among shaded methods, and 5/5 successes.
 Shading follows Table~\ref{tab:supervision-main}.}
 \label{tab:restaurant-absolute}
 \vspace{1mm}
 \centering\small\setlength{\tabcolsep}{3.9pt}
 \renewcommand{\arraystretch}{1.0}
 \begin{tabular}{@{}llrrrrrr@{}}
\toprule
& & \multicolumn{3}{c}{D+1} & \multicolumn{3}{c}{D+7} \\
\cmidrule(lr){3-5}\cmidrule(lr){6-8}
Backbone & Supervision & H/R/T$\uparrow$ & Labor$\downarrow$ & Seeds & H/R/T$\uparrow$ & Labor$\downarrow$ & Seeds \\
\midrule
\multicolumn{2}{l}{Human-Manager Reference} & 80.7/57.8/59.9 & 68.64 & -- & 80.7/57.8/59.9 & 68.64 & -- \\
\midrule
\multicolumn{8}{@{}l}{\textit{Tree-based models}} \\
XGBoost & Staffing target & 79.2/53.8/56.5 & 62.79$\pm$0.14 & 0/5 & 79.7/54.5/57.2 & 64.49$\pm$0.07 & 0/5 \\
 & Business + proxy & 80.1/56.9/60.4 & 45.61$\pm$0.35 & 0/5 & 79.6/56.2/60.0 & 45.21$\pm$0.16 & 0/5 \\
 & \method{} & \textbf{80.7/57.9/61.5} & 47.37$\pm$0.16 & 3/5 & \textbf{80.1/57.0/60.6} & 46.72$\pm$0.08 & 0/5 \\
\midrule
\multicolumn{8}{@{}l}{\textit{Neural models trained from scratch}} \\
MLP & Staffing target & 79.8/54.8/57.4 & 63.53$\pm$0.27 & 0/5 & 79.6/54.4/57.0 & 63.98$\pm$0.66 & 0/5 \\
 & Business + proxy & 80.6/57.9/61.4 & 46.95$\pm$0.53 & 2/5 & \cellcolor{blue!10}81.0/58.3/62.1 & \cellcolor{blue!10}\textbf{47.08}$\pm$0.70 & 4/5 \\
 & \method{} & \cellcolor{blue!10}\textbf{81.4/59.7/63.6} & \cellcolor{blue!10}\textbf{48.89}$\pm$0.47 & \textbf{5/5} & \cellcolor{blue!10}\textbf{81.4/59.3/63.2} & \cellcolor{blue!10}48.56$\pm$0.48 & \textbf{5/5} \\
\cmidrule(lr){1-8}
ResMLP & Staffing target & 79.7/54.6/57.3 & 63.68$\pm$0.20 & 0/5 & 79.0/53.4/56.2 & 62.98$\pm$0.63 & 0/5 \\
 & Business + proxy & 79.9/56.9/60.4 & 45.82$\pm$0.64 & 1/5 & 80.8/58.4/62.0 & 47.36$\pm$0.68 & 3/5 \\
 & \method{} & \cellcolor{blue!10}\textbf{81.5/59.7/63.7} & \cellcolor{blue!10}\textbf{48.64}$\pm$0.72 & 4/5 & \cellcolor{blue!10}\textbf{81.6/59.8/63.7} & \cellcolor{blue!10}\textbf{49.42}$\pm$0.55 & \textbf{5/5} \\
\cmidrule(lr){1-8}
N-HiTS & Staffing target & 77.9/51.6/54.6 & 57.13$\pm$1.95 & 0/5 & 77.9/51.5/54.6 & 57.14$\pm$2.02 & 0/5 \\
 & Business + proxy & 79.6/56.2/60.4 & 46.44$\pm$1.86 & 1/5 & 78.6/54.7/58.8 & 45.44$\pm$1.97 & 1/5 \\
 & \method{} & \cellcolor{blue!10}\textbf{83.0/61.7/65.4} & \cellcolor{blue!10}\textbf{50.34}$\pm$0.84 & \textbf{5/5} & \cellcolor{blue!10}\textbf{82.5/61.0/64.6} & \cellcolor{blue!10}\textbf{50.03}$\pm$1.17 & \textbf{5/5} \\
\cmidrule(lr){1-8}
TiDE & Staffing target & \textbf{82.2/57.9/59.9} & 66.29$\pm$2.87 & 3/5 & \cellcolor{blue!10}\textbf{82.3/58.1/60.0} & \cellcolor{blue!10}\textbf{66.63}$\pm$2.91 & 2/5 \\
 & Business + proxy & 80.7/58.3/62.2 & 42.95$\pm$1.98 & 3/5 & 80.7/58.5/62.4 & 43.16$\pm$1.62 & 3/5 \\
 & \method{} & 82.2/57.9/59.8 & 67.20$\pm$1.47 & 0/5 & 82.2/57.9/59.8 & 67.20$\pm$1.47 & 0/5 \\
\midrule
\multicolumn{8}{@{}l}{\textit{Pretrained models with full fine-tuning}} \\
Chronos-2 & Staffing target & 81.1/57.5/60.0 & 69.90$\pm$0.64 & 0/5 & \cellcolor{blue!10}81.5/57.8/60.2 & \cellcolor{blue!10}70.20$\pm$0.98 & 0/5 \\
 & Business + proxy & \cellcolor{blue!10}81.7/61.1/64.3 & \cellcolor{blue!10}\textbf{50.38}$\pm$1.85 & 4/5 & 79.9/57.8/61.3 & 47.95$\pm$2.00 & 2/5 \\
 & \method{} & \cellcolor{blue!10}\textbf{84.5/64.1/67.8} & \cellcolor{blue!10}67.24$\pm$4.02 & 4/5 & \cellcolor{blue!10}\textbf{84.9/64.7/68.4} & \cellcolor{blue!10}\textbf{67.95}$\pm$4.76 & 4/5 \\
\bottomrule
\end{tabular}

\end{table}

\clearpage
\begin{table}[H]
 \caption{MilkTea at P95. Units and highlighting follow Table~\ref{tab:restaurant-absolute}.
 The Seeds columns count runs that meet all three Reference thresholds with less labor.}
 \label{tab:milktea-absolute}
 \vspace{1mm}
 \centering\small\setlength{\tabcolsep}{3.9pt}
 \renewcommand{\arraystretch}{1.0}
 \begin{tabular}{@{}llrrrrrr@{}}
\toprule
& & \multicolumn{3}{c}{D+1} & \multicolumn{3}{c}{D+7} \\
\cmidrule(lr){3-5}\cmidrule(lr){6-8}
Backbone & Supervision & H/R/T$\uparrow$ & Labor$\downarrow$ & Seeds & H/R/T$\uparrow$ & Labor$\downarrow$ & Seeds \\
\midrule
\multicolumn{2}{l}{Human-Manager Reference} & 86.7/68.8/69.6 & 3.12 & -- & 86.7/68.8/69.6 & 3.12 & -- \\
\midrule
\multicolumn{8}{@{}l}{\textit{Tree-based models}} \\
XGBoost & Staffing target & 86.8/68.6/69.4 & 2.89$\pm$0.02 & 1/5 & 86.7/68.3/69.1 & 2.82$\pm$0.01 & 0/5 \\
 & Business + proxy & \cellcolor{blue!10}89.5/74.1/74.7 & \cellcolor{blue!10}\textbf{2.00}$\pm$0.04 & \textbf{5/5} & \cellcolor{blue!10}88.5/72.0/72.6 & \cellcolor{blue!10}\textbf{1.96}$\pm$0.03 & \textbf{5/5} \\
 & \method{} & \cellcolor{blue!10}\textbf{90.5/75.9/76.4} & \cellcolor{blue!10}2.18$\pm$0.04 & \textbf{5/5} & \cellcolor{blue!10}\textbf{89.0/73.1/73.7} & \cellcolor{blue!10}2.13$\pm$0.03 & \textbf{5/5} \\
\midrule
\multicolumn{8}{@{}l}{\textit{Neural models trained from scratch}} \\
MLP & Staffing target & 86.9/68.6/69.3 & 2.89$\pm$0.03 & 0/5 & 86.8/68.3/69.1 & 2.75$\pm$0.08 & 1/5 \\
 & Business + proxy & \cellcolor{blue!10}90.9/76.5/77.2 & \cellcolor{blue!10}\textbf{2.31}$\pm$0.06 & \textbf{5/5} & \cellcolor{blue!10}90.6/75.9/76.6 & \cellcolor{blue!10}\textbf{2.25}$\pm$0.02 & \textbf{5/5} \\
 & \method{} & \cellcolor{blue!10}\textbf{92.1/78.7/79.5} & \cellcolor{blue!10}3.09$\pm$0.04 & 4/5 & \cellcolor{blue!10}\textbf{91.4/77.6/78.3} & \cellcolor{blue!10}3.01$\pm$0.06 & \textbf{5/5} \\
\cmidrule(lr){1-8}
ResMLP & Staffing target & 85.2/65.7/66.6 & 2.56$\pm$0.06 & 0/5 & 86.0/67.1/67.9 & 2.70$\pm$0.12 & 0/5 \\
 & Business + proxy & \cellcolor{blue!10}87.4/70.8/71.6 & \cellcolor{blue!10}\textbf{2.08}$\pm$0.15 & 4/5 & 82.6/62.7/63.4 & 1.73$\pm$0.09 & 0/5 \\
 & \method{} & \cellcolor{blue!10}\textbf{90.7/76.1/76.9} & \cellcolor{blue!10}2.60$\pm$0.06 & \textbf{5/5} & \cellcolor{blue!10}\textbf{89.1/73.3/74.1} & \cellcolor{blue!10}\textbf{2.49}$\pm$0.06 & \textbf{5/5} \\
\cmidrule(lr){1-8}
N-HiTS & Staffing target & \cellcolor{blue!10}87.1/69.0/69.8 & \cellcolor{blue!10}3.03$\pm$0.10 & 1/5 & \cellcolor{blue!10}87.3/69.3/70.1 & \cellcolor{blue!10}2.99$\pm$0.12 & 3/5 \\
 & Business + proxy & \cellcolor{blue!10}\textbf{91.2/77.2/78.0} & \cellcolor{blue!10}2.35$\pm$0.05 & \textbf{5/5} & \cellcolor{blue!10}\textbf{91.6/77.8/78.6} & \cellcolor{blue!10}2.46$\pm$0.03 & \textbf{5/5} \\
 & \method{} & \cellcolor{blue!10}90.2/75.3/76.1 & \cellcolor{blue!10}\textbf{2.22}$\pm$0.08 & \textbf{5/5} & \cellcolor{blue!10}89.9/74.7/75.4 & \cellcolor{blue!10}\textbf{2.21}$\pm$0.08 & \textbf{5/5} \\
\cmidrule(lr){1-8}
TiDE & Staffing target & 86.5/67.7/68.6 & 2.77$\pm$0.11 & 2/5 & \cellcolor{blue!10}87.6/69.6/70.4 & \cellcolor{blue!10}2.89$\pm$0.02 & \textbf{5/5} \\
 & Business + proxy & \cellcolor{blue!10}\textbf{88.4/70.9/71.6} & \cellcolor{blue!10}\textbf{1.62}$\pm$0.02 & \textbf{5/5} & \cellcolor{blue!10}88.2/70.6/71.4 & \cellcolor{blue!10}\textbf{1.57}$\pm$0.06 & 4/5 \\
 & \method{} & \cellcolor{blue!10}88.1/70.4/71.2 & \cellcolor{blue!10}3.03$\pm$0.07 & 3/5 & \cellcolor{blue!10}\textbf{88.3/70.8/71.6} & \cellcolor{blue!10}3.03$\pm$0.06 & 3/5 \\
\midrule
\multicolumn{8}{@{}l}{\textit{Pretrained models with full fine-tuning}} \\
Chronos-2 & Staffing target & 86.9/68.6/69.4 & 2.95$\pm$0.06 & 1/5 & \cellcolor{blue!10}87.4/69.5/70.3 & \cellcolor{blue!10}3.02$\pm$0.14 & 3/5 \\
 & Business + proxy & \cellcolor{blue!10}\textbf{89.3/74.1/74.8} & \cellcolor{blue!10}\textbf{2.19}$\pm$0.08 & \textbf{5/5} & \cellcolor{blue!10}\textbf{89.8/74.8/75.5} & \cellcolor{blue!10}\textbf{2.23}$\pm$0.13 & \textbf{5/5} \\
 & \method{} & \cellcolor{blue!10}87.9/71.2/72.2 & \cellcolor{blue!10}2.48$\pm$0.14 & 4/5 & \cellcolor{blue!10}88.5/72.3/73.3 & \cellcolor{blue!10}2.47$\pm$0.14 & \textbf{5/5} \\
\bottomrule
\end{tabular}

\end{table}

\section{Calibration and the MilkTea MLP Tradeoff}
\label{app:calibration-analysis}

Using the same MilkTea MLP forecasts as in Table~\ref{tab:milktea-absolute},
we fit each rule on Validation and evaluate it on Test
(Table~\ref{tab:calibration-operating-points}).

\paragraph{Shared calibration.}
For each method, a single quantile and scale must meet all three Validation
thresholds across five seeds and two horizons. The scales apply to different
quantities. \method{} scales predicted role-hours, while Business + proxy
scales predicted revenue and transactions before inversion.

\begin{table}[H]
\caption{MilkTea MLP at P95. Each horizon shows five-seed Test means (\%).
Ranges span the ten scales selected separately by seed and horizon.}
\label{tab:calibration-operating-points}
\centering\small\setlength{\tabcolsep}{3pt}
\renewcommand{\arraystretch}{1.12}
\begin{tabular*}{\linewidth}{@{\extracolsep{\fill}}llcrrrrr@{}}
\toprule
& & & & \multicolumn{2}{c}{D+1} & \multicolumn{2}{c}{D+7} \\
\cmidrule(lr){5-6}\cmidrule(l){7-8}
Method & Calibration & $q$ & Scale & $C_{\min}$ & Saved & $C_{\min}$ & Saved \\
\midrule
Business + proxy & Shared & .50 & 1.0880 & 104.81 & 25.92 & 104.51 & 27.76 \\
\method{} & Shared & .95 & 1.3730 & 106.22 & 0.76 & 105.40 & 3.50 \\
\midrule
Business + proxy & Fixed $q$ & .95 & .9619 & 105.58 & 16.37 & 105.77 & 14.33 \\
Business + proxy & Per seed/horizon & .50 & .9247--1.0880 & 103.98 & 29.74 & 96.78 & 42.69 \\
\method{} & Per seed/horizon & .95 & .8284--1.3730 & 105.95 & 6.17 & 103.25 & 24.35 \\
\bottomrule
\end{tabular*}
\end{table}

\paragraph{Separate calibration.}
At D+7, separate calibration raises mean savings for \method{} from
3.50\% to 24.35\% while maintaining mean Reference support.
Business + proxy saves 42.69\% but misses support. At D+1 it meets
support and saves more than \method{}.

\clearpage
\section{Sensitivity to the Proxy Percentile}
\label{app:percentile-sensitivity}

We repeat the N-HiTS and MLP comparisons at P90 and P97.5 with the same
action grid and 400-observation threshold. At each percentile, we fit the
proxy on Train, rebuild labels, retrain \method{} and recalibrate all
methods on Validation. Tables~\ref{tab:sensitivity-p90} and~\ref{tab:sensitivity-p975}
add sample standard deviations to Table~\ref{tab:sensitivity-main}.
Table~\ref{tab:supervision-main} reports P95.

\begin{table}[H]
\caption{P90. Test mean $\pm$ sample SD (\%, 5 seeds).
Highlighting follows Table~\ref{tab:supervision-main}.}
\label{tab:sensitivity-p90}
\centering\small\setlength{\tabcolsep}{6.25pt}\renewcommand{\arraystretch}{1.12}
\begin{tabular}{@{}llrrrrrr@{}}
\toprule
& & \multicolumn{2}{c}{Staffing target} & \multicolumn{2}{c}{Business + proxy} & \multicolumn{2}{c}{\method{}} \\
Backbone & Lead & $C_{\min}\uparrow$ & Saved$\uparrow$ & $C_{\min}\uparrow$ & Saved$\uparrow$ & $C_{\min}\uparrow$ & Saved$\uparrow$ \\
\midrule
\multicolumn{8}{@{}l}{\textbf{Restaurant}} \\
N-HiTS & D+1 & 86.6$\pm$4.3 & 17.9$\pm$2.8 & 99.1$\pm$2.1 & 23.5$\pm$2.8 & \cellcolor{blue!10}\textbf{103.7}$\pm$1.8 & \cellcolor{blue!10}\textbf{22.6}$\pm$2.8 \\
N-HiTS & D+7 & 86.5$\pm$4.2 & 18.0$\pm$2.8 & 96.9$\pm$3.4 & 25.1$\pm$3.1 & \cellcolor{blue!10}\textbf{102.5}$\pm$2.0 & \cellcolor{blue!10}\textbf{23.3}$\pm$3.1 \\
MLP & D+1 & 92.5$\pm$0.4 & 9.1$\pm$0.4 & 99.5$\pm$0.7 & 22.3$\pm$0.9 & \textbf{100.0}$\pm$1.2 & 25.1$\pm$1.0 \\
MLP & D+7 & 92.3$\pm$0.7 & 8.6$\pm$0.9 & \cellcolor{blue!10}\textbf{101.3}$\pm$1.2 & \cellcolor{blue!10}21.8$\pm$1.2 & \cellcolor{blue!10}100.4$\pm$0.5 & \cellcolor{blue!10}\textbf{25.8}$\pm$0.6 \\
\midrule
\multicolumn{8}{@{}l}{\textbf{MilkTea}} \\
N-HiTS & D+1 & 98.0$\pm$0.5 & 3.3$\pm$3.1 & \cellcolor{blue!10}\textbf{105.5}$\pm$0.8 & \cellcolor{blue!10}3.0$\pm$0.8 & \cellcolor{blue!10}105.0$\pm$1.0 & \cellcolor{blue!10}\textbf{12.9}$\pm$2.5 \\
N-HiTS & D+7 & 97.9$\pm$1.0 & 4.8$\pm$3.6 & \cellcolor{blue!10}\textbf{106.7}$\pm$1.0 & \cellcolor{blue!10}-1.4$\pm$1.7 & \cellcolor{blue!10}106.4$\pm$0.9 & \cellcolor{blue!10}\textbf{9.6}$\pm$4.5 \\
MLP & D+1 & 96.8$\pm$0.3 & 13.1$\pm$1.3 & \cellcolor{blue!10}\textbf{105.9}$\pm$0.5 & \cellcolor{blue!10}\textbf{2.5}$\pm$1.1 & \cellcolor{blue!10}105.5$\pm$1.0 & \cellcolor{blue!10}1.9$\pm$2.1 \\
MLP & D+7 & 94.4$\pm$0.4 & 19.8$\pm$2.6 & \cellcolor{blue!10}\textbf{105.6}$\pm$0.9 & \cellcolor{blue!10}\textbf{3.7}$\pm$0.5 & \cellcolor{blue!10}104.8$\pm$1.1 & \cellcolor{blue!10}2.0$\pm$2.3 \\
\bottomrule
\end{tabular}

\end{table}

\paragraph{Where support falls short.}
All three shortfalls for \method{} occur on Restaurant.
At P90, MLP reaches $99.96\%$ at D+1, rounded to $100.0\%$ in
Table~\ref{tab:sensitivity-p90}. At P97.5, N-HiTS reaches $98.90\%$ at D+1
and $96.61\%$ at D+7.

\begin{table}[H]
\caption{P97.5. Test mean $\pm$ sample SD (\%, 5 seeds).
Highlighting follows Table~\ref{tab:supervision-main}.}
\label{tab:sensitivity-p975}
\centering\small\setlength{\tabcolsep}{6.25pt}\renewcommand{\arraystretch}{1.12}
\begin{tabular}{@{}llrrrrrr@{}}
\toprule
& & \multicolumn{2}{c}{Staffing target} & \multicolumn{2}{c}{Business + proxy} & \multicolumn{2}{c}{\method{}} \\
Backbone & Lead & $C_{\min}\uparrow$ & Saved$\uparrow$ & $C_{\min}\uparrow$ & Saved$\uparrow$ & $C_{\min}\uparrow$ & Saved$\uparrow$ \\
\midrule
\multicolumn{8}{@{}l}{\textbf{Restaurant}} \\
N-HiTS & D+1 & 90.9$\pm$2.3 & 19.0$\pm$3.0 & 95.1$\pm$3.5 & 40.0$\pm$2.6 & \textbf{98.9}$\pm$4.0 & 34.5$\pm$4.3 \\
N-HiTS & D+7 & 91.2$\pm$2.1 & 19.3$\pm$2.9 & 93.2$\pm$3.9 & 41.1$\pm$2.6 & \textbf{96.6}$\pm$4.8 & 36.2$\pm$3.7 \\
MLP & D+1 & 94.0$\pm$0.3 & 11.7$\pm$0.4 & 99.5$\pm$1.1 & 38.4$\pm$0.7 & \cellcolor{blue!10}\textbf{100.7}$\pm$0.4 & \cellcolor{blue!10}\textbf{34.5}$\pm$0.8 \\
MLP & D+7 & 93.3$\pm$0.4 & 11.3$\pm$0.8 & 99.4$\pm$1.6 & 38.4$\pm$0.8 & \cellcolor{blue!10}\textbf{100.8}$\pm$0.5 & \cellcolor{blue!10}\textbf{34.0}$\pm$0.7 \\
\midrule
\multicolumn{8}{@{}l}{\textbf{MilkTea}} \\
N-HiTS & D+1 & 98.8$\pm$0.9 & 8.9$\pm$3.2 & \cellcolor{blue!10}102.8$\pm$0.1 & \cellcolor{blue!10}\textbf{36.2}$\pm$0.3 & \cellcolor{blue!10}\textbf{102.9}$\pm$0.2 & \cellcolor{blue!10}25.6$\pm$3.9 \\
N-HiTS & D+7 & 98.2$\pm$0.8 & 10.4$\pm$2.2 & \cellcolor{blue!10}103.0$\pm$0.1 & \cellcolor{blue!10}\textbf{32.3}$\pm$0.8 & \cellcolor{blue!10}\textbf{103.2}$\pm$0.4 & \cellcolor{blue!10}25.4$\pm$4.0 \\
MLP & D+1 & 98.2$\pm$0.3 & 11.5$\pm$0.9 & \cellcolor{blue!10}102.6$\pm$0.2 & \cellcolor{blue!10}\textbf{29.3}$\pm$2.0 & \cellcolor{blue!10}\textbf{102.9}$\pm$0.2 & \cellcolor{blue!10}23.3$\pm$0.8 \\
MLP & D+7 & 97.2$\pm$0.7 & 14.9$\pm$1.6 & \cellcolor{blue!10}\textbf{102.8}$\pm$0.2 & \cellcolor{blue!10}\textbf{31.4}$\pm$0.5 & \cellcolor{blue!10}102.2$\pm$0.2 & \cellcolor{blue!10}26.3$\pm$1.0 \\
\bottomrule
\end{tabular}

\end{table}

On MilkTea, N-HiTS with \method{} saves more labor than Business + proxy at
P90 and less at P97.5. Both meet mean Reference support at both horizons.

At each percentile, the same proxy defines labels and evaluates staffing.
Future work could use an independently fitted proxy and directly measure
service quality and worker outcomes.

\end{document}